\documentclass[runningheads]{llncs}
\usepackage[T1]{fontenc}
\usepackage{newtxtext}       %
\usepackage[varvw]{newtxmath}       

\usepackage{graphicx}
\usepackage{hyperref}
\usepackage{color}

\newif\ifisReview

\isReviewfalse  

\newcommand{\authorsList}{%
  \ifisReview
    [Author list redacted for blind review]%
  \else
    Carmen Giaccotto\inst{1} \and
    Basudha Pal\inst{2} \and
    Roberto Basla\inst{1} \and
    Muhammad Umair\inst{2} \and
    Luc Duong\inst{3}%
  \fi
}

\newcommand{\affiliation}{%
  \ifisReview
    [Affiliation redacted for blind review]%
  \else
    Politecnico di Milano, Milan, Italy
    \and
    Johns Hopkins University, Baltimore, MD, USA
    \and
    École de technologie supérieure, Montréal, QC, Canada
  \fi
}

\newcommand{\RealGTVolume}{M}
\newcommand{\SynthGTVolume}{\widetilde{\RealGTVolume}}

\newcommand{\Height}{H}
\newcommand{\Width}{W}
\newcommand{\Depth}{D}

\newcommand{\RealDataset}{T\!R}

\newcommand{\NRealAnnotated}{N}
\newcommand{\RealIndex}{i}

\newcommand{\HeartStructureMesh}{S}
\newcommand{\HeartStructureIndex}{a}

\newcommand{\VerticesSet}{V}
\newcommand{\FacesSet}{F}
\newcommand{\NVertices}{v}
\newcommand{\NFaces}{f}

\newcommand{\Vertex}{p}

\newcommand{\PointToPointMap}{\text{P2P}}

\newcommand{\RealImage}{I}                        
\newcommand{\SynthImage}{\widetilde{\RealImage}} 
\newcommand{\ClinicalLabels}{\mathcal{D}}         
\newcommand{\Region}{\Omega}                     
\newcommand{\TgtIndex}{j}

\newcommand{\SDF}{\varphi}
\newcommand{\MarchingCubes}{\operatorname{MC}}

\newcommand{\Eigenbasis}{\Phi}                                 
\newcommand{\AreaMatrix}{A}
\newcommand{\NEigen}{k}

\newcommand{\ScaleFactor}{s}                                    
\newcommand{\InterpWeight}{\alpha}                              
\newcommand{\SynthVerticesSet}{\widetilde{\VerticesSet}}

\newcommand{\OtherStructureIndex}{b}               
\newcommand{\ContactArea}{c}

\newcommand{\ContactZone}{Z}                       
\newcommand{\Atlas}{P}                             
\newcommand{\Translation}{\mathbf{t}}             
\newcommand{\CandidateSet}{\mathcal{C}}            
\newcommand{\SynthRegion}{\widetilde{\Region}}    

\newcommand{\Displacement}{U}

\newcommand{\hOneSpacePre}{\vspace{-2mm}}
\newcommand{\hOneSpacePost}{\vspace{-2mm}}
\newcommand{\hTwoSpacePre}{\vspace{-2mm}}
\newcommand{\hTwoSpacePost}{\vspace{-1mm}}

\newcommand{\eqSpacePre}{\vspace{-2mm}}
\newcommand{\eqSpacePost}{

\vspace{-2mm} \noindent}
\newcommand{\eqShortSpacePost}{

\vspace{-1mm} \noindent}

\begin{document}
\title{Synthesizing Congenital Heart Anatomies by Structure-Wise Shape Interpolation}
%
%
\author{\authorsList}
\authorrunning{\ifisReview Anonymous Author(s)\else F. Author et al.\fi}
\institute{\affiliation}
\maketitle              
\begin{abstract}
Accurate whole-heart segmentation in three-dimensional Cardiovascular Magnetic Resonance (CMR) remains challenging in Congenital Heart Disease (CHD), where anatomical variability is high and labeled data are scarce. HVSMR-2.0, the first public CMR dataset with whole-heart annotations for CHD, contains only 60 volumes. Synthetic data could expand this limited training set, but plausible congenital anatomies must keep the shape features of their defects and the correct contacts between cardiac structures. This study proposes a method for generating synthetic ground-truth whole-heart label maps (GTs) paired with CMR volumes. GTs are represented as meshes of eight heart structures, each extracted from its smoothed signed distance field. New GTs are generated by interpolating pairs of heart structures between patients with similar clinical labels, aligning and rescaling the target structure to the source and matching their shapes with functional maps. To reassemble a coherent heart, a contact-guided recomposition step restores source anatomical contacts, prevents implausible intersections between noncontacting structures, and regularizes structure positions using an anatomical atlas. The source CMR volume and GT are then warped by a single invertible deformation field derived from these anatomical changes. Evaluated on HVSMR-2.0, the method generates hearts whose shape descriptors are mostly consistent with those of real patients. Adding synthetic pairs to real training volumes improves nnU-Net segmentation of mild and moderate cases and of the great vessels, while synthetic pairs alone approach real-data performance without fully replicating it. These results indicate that structure-wise shape interpolation generates plausible congenital heart anatomies and is a valid form of data augmentation.

\end{abstract}

\section{Introduction}
\hOneSpacePost
Congenital heart disease (CHD) affects about 1\% of live births \cite{van_der_linde_birth_2011} and is the leading cause of infant death attributable to birth defects \cite{centers_for_disease_control_and_prevention_cdc_trends_1998}. Cardiovascular magnetic resonance (CMR) is well suited to children with CHD, because it is non-invasive and does not use ionizing radiation, which limits the use of computed tomography for serial examinations \cite{ntsinjana_role_2011}. Imaging these patients is difficult, since their hearts are small, their heart rates are fast and their anatomy is complex \cite{ntsinjana_role_2011}. A whole-heart segmentation of the 3D CMR volume gives a 3D model of the patient's heart, which can help to plan surgery \cite{valverde_three-dimensional_2017,lau_threedimensional_2018}, but segmenting all chambers and great vessels by hand takes 8 to 16 hours, depending on the case \cite{pace_hvsmr-20_2024}.
\newline
\indent Deep learning methods for medical image segmentation need training data that cover the anatomical variation of the target patients. Synthetic data can add new anatomies to the training set, each given as a label map with a matching image. For whole-heart segmentation of 3D CMR images in CHD, annotated data are very limited, and segmentation accuracy depends strongly on training set size: the Dice score of a U-Net \cite{navab_u-net_2015} goes from 87.7 to 90.7 on \textit{mild} and \textit{moderate} cases and from 64.6 to 84.9 on \textit{severe} cases (as classified in \cite{pace_hvsmr-20_2024}) when the training set grows from the 20 images of HVSMR to 48 images \cite{pace_learned_2022}. Together with 12 test images, these 48 images form HVSMR-2.0, the first public CMR dataset with whole-heart labels for CHD, containing only 60 CMR volumes \cite{pace_hvsmr-20_2024}. Generating annotated hearts with new but plausible anatomy from these few examples can help train segmentation networks more effectively on CMR volumes of patients with CHD.
\newline
\indent Creating a new heart means changing the anatomy of real patients while keeping it plausible. A generative model can learn to produce new anatomies \cite{dou_generative_2025,kong_sdf4chd_2024}, but it needs many training examples \cite{dou_generative_2025}, while the training set of HVSMR-2.0 contains only 48 hearts. Simple augmentations, such as rotations or elastic deformations, only move or stretch existing hearts. New shapes can instead be obtained by mixing the anatomy of two patients, but this requires mapping the segmentation of one heart onto that of the other. In CHD this mapping is hard to find, since two hearts can differ in the size, shape and position of their structures, and even in which structures are present~\cite{pace_hvsmr-20_2024}. Finally, the heart is made of eight structures that touch each other, and which structures are connected is part of the definition of many defects \cite{pace_hvsmr-20_2024,anderson_sequential_1984}. Changing the shape of the structures can separate two that should be connected, or merge two that should stay apart, so a new heart can be wrong even if its structures look plausible.
\newline
\indent Existing methods cannot be applied directly to this setting. Generative models of 3D cardiac anatomy were largely designed for normal anatomies and trained on hundreds of shapes \cite{dou_generative_2025}. Those that assemble the heart from separate structures fix the touching ones with a common template, and the authors note that this excludes anatomies whose topology varies between patients \cite{dou_generative_2025}. To the best of our knowledge, the only generative model for CHD anatomy learns how each combination of defect types changes the heart, from 67 CT volumes covering six types \cite{kong_sdf4chd_2024}, while in HVSMR-2.0 most combinations of clinical labels, that is, of diagnoses, prior surgeries and coincident variants, appear in a single patient~\cite{pace_hvsmr-20_2024}. Methods that synthesize images either need a label map as input \cite{fernandez_synthesizing_2025,wolkerstorfer_synthetically_2026} or generate 2D images without one \cite{diller_utility_2020}. Collectively, these limitations highlight the need for a data-efficient synthesis framework that accommodates heterogeneous congenital anatomies, preserves patient-specific anatomical relationships, and generates volumetric images with corresponding whole-heart annotations.
\newline
\indent This work proposes a method that generates synthetic ground-truth label maps (GTs) paired with CMR volumes from few annotated patients without training a generative network. Each GT is represented by meshes of its eight heart structures. New structures are generated by interpolating each structure of a patient toward the same structure of a patient with similar clinical labels, with correspondences estimated only between homologous structures. A contact-guided recomposition then rebuilds a coherent heart: it restores the contacts of the source patient, keeps apart structures that never touch, and places the structures according to an anatomical atlas. Finally, the CMR volume of the source is warped by a single invertible deformation derived from these anatomical changes, so that image and GT match by construction. On HVSMR-2.0, 69.6\% of the generated hearts have shape descriptors within the range of real patients, and a cardiovascular radiologist distinguished real from synthetic pairs in 59.2\% of the cases. Adding the synthetic pairs to the real training set improves nnU-Net segmentation of mild and moderate cases and of the great vessels, with comparable accuracy on severe cases, and training on synthetic pairs alone reaches 93.5\% of the Dice score obtained with real data. Since each new heart lies between two real patients, the method enriches the variability of the training set but cannot create defects that are absent from it.

\hOneSpacePre
\section{Method}
\hOneSpacePost
\label{sec:method}
\subsection{Problem formulation}\label{sec:problem}
\hTwoSpacePost
\begin{figure}[t]
  \centering
  \includegraphics[width=.9\textwidth]{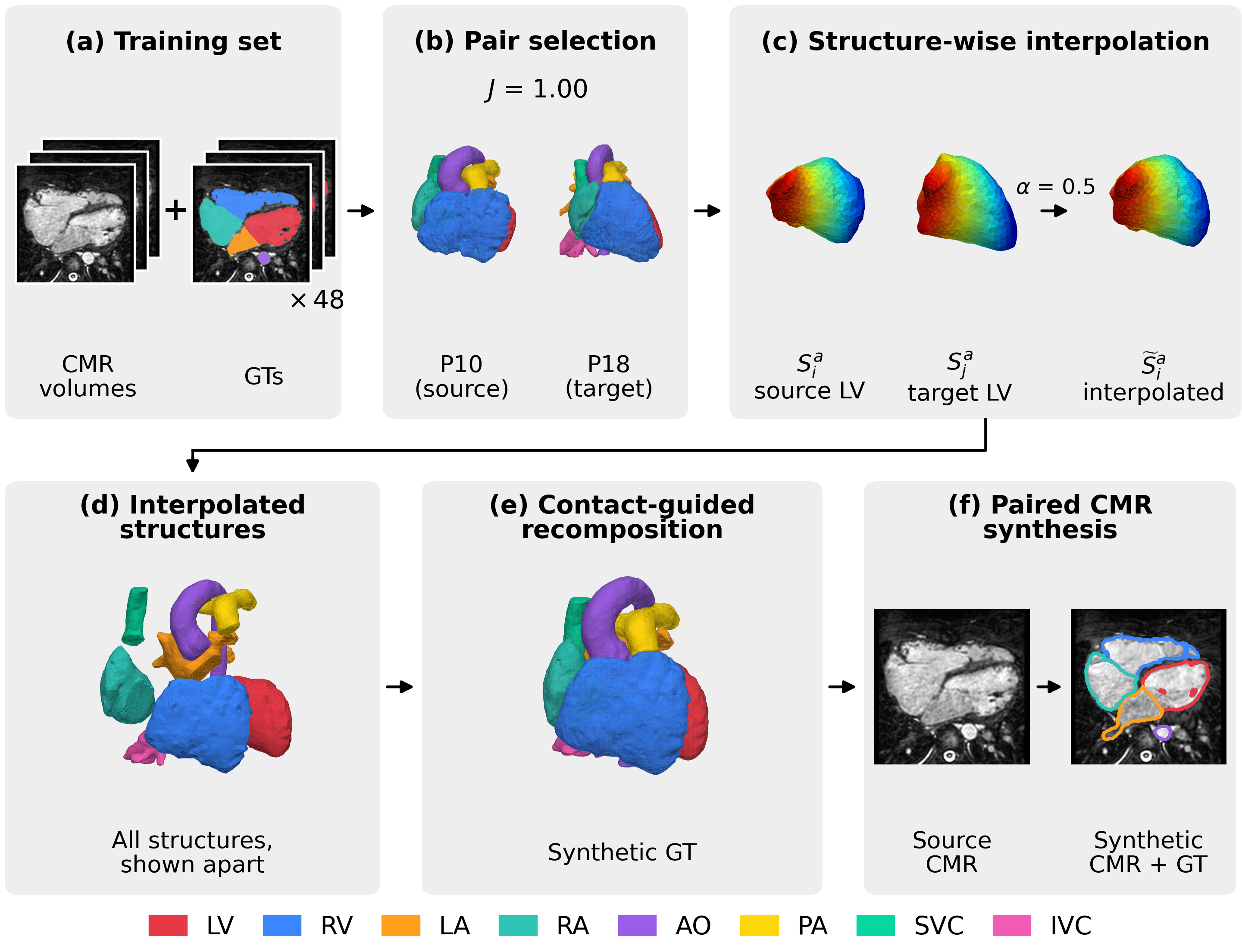}
  \vspace{-4mm}
  \caption{Overview of the method on one pair (source P10, target P18). (a) Training set of CMR volumes and GTs. (b) Pair selection: surface meshes of a source and a target with similar clinical labels, with their Jaccard index $J$. (c) Structure-wise interpolation of an example structure (LV): colors are assigned on the target and transferred to the source through the point-to-point map; matching colors show corresponding points, and the interpolated structure ($\alpha = 0.5$) keeps the correspondence of the source. (d) All interpolated structures, shown apart for clarity. (e) Synthetic GT after contact-guided recomposition. (f) The source CMR volume is warped into the synthetic CMR volume, shown with the contours of the synthetic GT.}
  \label{fig:overview} \vspace{-3mm}
\end{figure}

This work focuses on the generation of ground-truth whole-heart label maps (GTs) paired with the corresponding CMR volumes. A GT volume $\RealGTVolume$ has dimensions $\Height \times \Width \times \Depth$:
\eqSpacePre
\begin{equation}
  \RealGTVolume \in \{0, 1, \dots, 8\}^{\Height \times \Width \times \Depth},
\end{equation}
\eqSpacePost
where label 0 indicates the background and labels $1, \dots, 8$ indicate the heart structures defined in HVSMR-2.0 \cite{pace_hvsmr-20_2024}: the left and right ventricles (LV, RV), the left and right atria (LA, RA), the aorta (AO), the pulmonary artery (PA), and the superior and inferior venae cavae (SVC, IVC), shown in Fig. \ref{fig:overview}.

A small annotated dataset $\RealDataset = \{(\RealGTVolume_\RealIndex, \RealImage_\RealIndex, \ClinicalLabels_\RealIndex)\}_{\RealIndex=1}^{\NRealAnnotated}$ is assumed to be available (Fig. \ref{fig:overview}a), where $\RealImage_\RealIndex$ is the CMR volume of patient $\RealIndex$ and $\ClinicalLabels_\RealIndex$ is its set of clinical labels, that is, the diagnoses, prior surgeries and coincident variants recorded for patient $\RealIndex$ in HVSMR-2.0 \cite{pace_hvsmr-20_2024}. Structure $\HeartStructureIndex$ of patient $\RealIndex$ occupies the (possibly empty) region $\Region_\RealIndex^\HeartStructureIndex = \{\mathbf{x} : \RealGTVolume_\RealIndex(\mathbf{x}) = \HeartStructureIndex\}$, where $\mathbf{x}$ denotes a voxel position. In HVSMR-2.0, for example, a single ventricle is labeled as LV and a common atrium as LA, so that the RV or the RA is absent \cite{pace_hvsmr-20_2024}.

The goal is to generate pairs $(\SynthGTVolume, \SynthImage)$ whose anatomy differs from that of the training patients but remains plausible, and in which $\SynthGTVolume$ matches the anatomy visible in $\SynthImage$, so that the pairs can be added to the training set of a segmentation network. Plausibility concerns both the shape of each structure and the arrangement of the whole heart. Each structure must keep the shape features of the defects it comes from, and the structures must keep the correct contacts with each other as in the segmental description of the heart used in clinical practice~\cite{anderson_sequential_1984}.

\hTwoSpacePre
\subsection{Data preparation}\label{sec:dataprep}
\hTwoSpacePost

\paragraph{Surface extraction.}
Each heart structure of a real GT $\RealGTVolume_\RealIndex$ is first encoded as a triangle mesh (Fig. \ref{fig:overview}b). Surfaces extracted directly from binary masks show staircase artifacts \cite{whitaker_reducing_2000}, which would add high-frequency detail unrelated to the anatomy. The region $\Region_\RealIndex^\HeartStructureIndex$, with internal holes filled, is therefore converted into a signed distance function $\SDF_\RealIndex^\HeartStructureIndex$, negative inside and shifted by half a voxel so that its zero level lies on the voxel boundaries. To reduce the staircase artifacts, this function is smoothed by convolution with a Gaussian filter $G_\sigma$ ($\sigma = 1$ voxel). The mesh is the zero level set of the smoothed function, extracted with marching cubes (MC) \cite{lorensen_marching_1987,lewiner_efficient_2003}, which takes as input the function and the level to extract:
\eqSpacePre
\begin{equation}
  \HeartStructureMesh_\RealIndex^\HeartStructureIndex
  = \MarchingCubes\big(G_\sigma * \SDF_\RealIndex^\HeartStructureIndex,\, 0\big),
  \quad \HeartStructureIndex \in \{1, \dots, 8\},\ \RealIndex \in \{1, \dots, \NRealAnnotated\},
\end{equation}
\eqSpacePost
where each mesh $\HeartStructureMesh_\RealIndex^\HeartStructureIndex = (\VerticesSet_\RealIndex^\HeartStructureIndex, \FacesSet_\RealIndex^\HeartStructureIndex)$ consists of a set of vertices $\VerticesSet_\RealIndex^\HeartStructureIndex \in \mathbb{R}^{\NVertices \times 3}$ and a set of faces $\FacesSet_\RealIndex^\HeartStructureIndex \in \{1, \dots, \NVertices\}^{\NFaces \times 3}$, which define a triangulation of the surface of the structure. Absent structures have no mesh. Only the largest connected component is kept, and processed with the isotropic remeshing of Botsch and Kobbelt \cite{botsch_remeshing_2004}, with 10 iterations and a target edge length that gives about 2000 faces, so that all structures have a comparable resolution.

\paragraph{Pair selection.}
Each synthetic pair is generated from a source patient $\RealIndex$ and a target patient $\TgtIndex$ of $\RealDataset$ with similar clinical labels (Fig. \ref{fig:overview}b). Their similarity is measured by the Jaccard index
\begin{equation}
  J(\ClinicalLabels_\RealIndex, \ClinicalLabels_\TgtIndex) =
  \frac{|\ClinicalLabels_\RealIndex \cap \ClinicalLabels_\TgtIndex|}
       {|\ClinicalLabels_\RealIndex \cup \ClinicalLabels_\TgtIndex|},
\end{equation}
\eqShortSpacePost
and every pair with $J \geq 0.3$ is used in both directions, so that each patient of the pair acts once as source and once as target. A pair is discarded when a structure present in the source has no counterpart in the target.

\hTwoSpacePre
\subsection{Generation of new heart structures}\label{sec:generation}
\hTwoSpacePost
New heart structures are generated by interpolating each source structure toward the same structure of the target (Fig. \ref{fig:overview}c), following the idea proposed in \cite{basla_expert-driven_2024}. This requires point-to-point maps ($\PointToPointMap$) between the two structures, which are estimated with the functional maps framework \cite{ovsjanikov_functional_2012}:
\eqSpacePre
\begin{equation}
  \PointToPointMap\big(\HeartStructureMesh_\RealIndex^\HeartStructureIndex,
  \HeartStructureMesh_\TgtIndex^\HeartStructureIndex\big)
  \in \{0,1\}^{\NVertices_\RealIndex \times \NVertices_\TgtIndex},
\end{equation}
\eqSpacePost
whose entry $(\Vertex, q)$ is 1 if the vertex $\Vertex$ of the source corresponds to the vertex $q$ of the target. The functional map is computed without landmarks, from wave kernel signatures \cite{aubry_wave_2011} refined with ZoomOut \cite{melzi_zoomout_2019}. Correspondences are estimated only between homologous structures, never between whole hearts, so that they can be found even when the two hearts differ in the arrangement of their structures. Since each structure is processed independently, the structure index is omitted below, and $\PointToPointMap$ denotes the map between $\HeartStructureMesh_\RealIndex = (\VerticesSet_\RealIndex, \FacesSet_\RealIndex)$ and $\HeartStructureMesh_\TgtIndex = (\VerticesSet_\TgtIndex, \FacesSet_\TgtIndex)$.

Before the estimation, the two structures are centered on their centroids and rigidly aligned with the point-to-plane iterative closest point (ICP) algorithm \cite{besl_method_1992,chen_object_1992}. Since all patients are scanned in a similar position, ICP is initialized with the scanner orientation. Initializations from the principal axes replace it only when they fit more than 10\% better, which avoids flipped solutions on nearly symmetric structures such as the vessels.

Each new structure is obtained in the aligned frame. The target is first rescaled by $\ScaleFactor$, the cube root of the ratio between the numbers of heart voxels of the source and the target, so that the size of the source heart is preserved. Every source vertex is then moved toward its corresponding target vertex. The displacement is $\Displacement = \ScaleFactor \cdot \PointToPointMap \cdot \VerticesSet_\TgtIndex - \VerticesSet_\RealIndex$, where $\PointToPointMap \cdot \VerticesSet_\TgtIndex$ gives, for every source vertex, the position of its corresponding target vertex. Since a few wrong correspondences make $\Displacement$ noisy, only its smooth part is applied:
\eqSpacePre
\begin{equation}
  \SynthVerticesSet_\RealIndex = \VerticesSet_\RealIndex
  + \InterpWeight\, \Eigenbasis \Eigenbasis^{\top} \AreaMatrix\, \Displacement,
\end{equation}
\eqSpacePost
where $\InterpWeight \in [0, 1]$ is the interpolation weight and $\Eigenbasis \Eigenbasis^{\top} \AreaMatrix$ is a low-pass filter that keeps the first $\NEigen = 100$ Laplace--Beltrami eigenfunctions $\Eigenbasis$ of the source, with $\AreaMatrix$ its diagonal matrix of vertex areas \cite{vallet_spectral_2008}. Only the displacement is filtered, so the details of the source are kept, and $\InterpWeight$ controls how much of the smooth displacement is applied. The new structure is then moved back to the source position and converted into a voxel mask.

\hTwoSpacePre
\subsection{Contact-guided recomposition}\label{sec:gtrecon}
\hTwoSpacePost
The new structures (Fig. \ref{fig:overview}d) are generated one by one, so the contacts between them are not guaranteed: if they are put back at the positions of the source structures, they can overlap or detach. The synthetic GT is therefore rebuilt by moving each structure so that it touches the right structures (Fig. \ref{fig:overview}e). In this section, $\HeartStructureIndex$ and $\OtherStructureIndex$ denote two structures, and all quantities refer to the source unless a patient index is given.

\paragraph{Contact rules.} 
Let $\ContactArea_\RealIndex(\HeartStructureIndex, \OtherStructureIndex)$ be the contact area
between $\HeartStructureIndex$ and $\OtherStructureIndex$ in patient $\RealIndex$. Each pair of structures is
\begin{equation}
  \begin{cases}
    \text{adjacent}  & \text{if } \ContactArea_\RealIndex(\HeartStructureIndex, \OtherStructureIndex) \geq 10\,\text{mm}^2,\\
    \text{forbidden} & \text{if } \ContactArea_\RealIndex(\HeartStructureIndex, \OtherStructureIndex)
                       = \ContactArea_\TgtIndex(\HeartStructureIndex, \OtherStructureIndex) = 0,\\
    \text{optional}  & \text{otherwise.}
  \end{cases}
\end{equation}
Adjacent structures must touch where they touch in the source, forbidden structures must stay apart, and optional structures may touch at most as much as in the source or the target. Where $\HeartStructureIndex$ touches $\OtherStructureIndex$ is described by the contact zone, the vertices of $\HeartStructureIndex$ close to $\OtherStructureIndex$:
\eqSpacePre
\begin{equation}
  \ContactZone(\HeartStructureIndex, \OtherStructureIndex) =
  \{\Vertex \in \VerticesSet^\HeartStructureIndex :
  \operatorname{dist}(\Vertex, \Region^\OtherStructureIndex) \leq 2\,\text{mm}\},
\end{equation}
\eqSpacePost
where $\operatorname{dist}(\Vertex, \Region^\OtherStructureIndex) = \min_{\mathbf{x} \in \Region^\OtherStructureIndex} \lVert \Vertex - \mathbf{x} \rVert$ is the Euclidean distance from $\Vertex$ to the closest voxel of $\OtherStructureIndex$. The new structure has the same vertices as the source structure, so the same contact zones tell where its contacts must be.

\paragraph{Placement.}
The structures are placed one at a time, starting from the chambers, and each one is only translated, by a vector $\Translation$. The admissible translations $\CandidateSet^\HeartStructureIndex$ are those that respect the contact rules with the structures already placed and bring the contact zones of $\HeartStructureIndex$ as close as possible to those of its adjacent partners. Among them, an anatomical atlas chooses the most likely position:
\eqSpacePre
\begin{equation}
  \Translation^\HeartStructureIndex = \arg\max_{\Translation \in \CandidateSet^\HeartStructureIndex}
  \sum_{\mathbf{x} \in \SynthRegion^\HeartStructureIndex}
  \operatorname{logit} \Atlas^\HeartStructureIndex(\mathbf{x} + \Translation),
\end{equation}
\eqShortSpacePost
where $\Translation^\HeartStructureIndex$ is the chosen translation of $\HeartStructureIndex$ and $\SynthRegion^\HeartStructureIndex$ are the voxels of the new structure. The atlas $\Atlas^\HeartStructureIndex(\mathbf{x})$ is the fraction of training hearts, of the same severity group as the source and aligned to it, in which $\mathbf{x}$ belongs to $\HeartStructureIndex$, and $\operatorname{logit} P = \log\big(P/(1-P)\big)$. Since the logit is positive where $\HeartStructureIndex$ is likely ($\Atlas^\HeartStructureIndex > 0.5$) and negative where it is unlikely, the chosen position is the one that best overlaps the region where $\HeartStructureIndex$ usually lies.

\paragraph{GT post-processing.}
Small gaps between adjacent structures are closed by moving their contact zones toward each other. A voxel claimed by two structures is assigned to the one whose boundary is farther from it. A new heart is discarded if a structure cannot be placed or a contact rule is broken.

\hTwoSpacePre
\subsection{Paired CMR volume synthesis}\label{sec:image}
\hTwoSpacePost
The synthetic CMR volume is obtained by deforming the source volume to the new anatomy (Fig. \ref{fig:overview}f), following the idea of embedding simulated data into a real image background \cite{fernandez_synthesizing_2025}. In the original work, the real image is registered to a simulated aorta chosen without regard to the shape of the real one. Here, the synthetic heart is generated from the source itself, so the displacement of every vertex of the source meshes to its position in the synthetic GT is already known, and no registration is needed. These displacements are spread into a single smooth velocity field for the whole heart, which vanishes away from the heart, and integrated by scaling and squaring \cite{larsen_log-euclidean_2006} so that the deformation is invertible. The same deformation is applied to the CMR volume and to the GT of the source. Five correction steps then bring the deformed GT onto the recomposed one: each step matches the boundary of every deformed structure to the boundary of the same structure in the recomposed GT, and adds a small invertible deformation that closes the difference. Image and GT are therefore deformed together and match by construction. The contact rules are checked again on this final GT.

\hOneSpacePre
\section{Experiments and Results}
\hOneSpacePost
\label{sec:results}
We evaluate the method on HVSMR-2.0 in three stages: the anatomical plausibility of generated hearts, the realism of synthetic pairs for a cardiovascular radiologist, and their use in segmentation network training. Finally, an ablation study examines whether explicit skeleton-guided supervision further improves segmentation of complex congenital anatomies.

\hTwoSpacePre
\subsection{Experimental setup}
\hTwoSpacePost
HVSMR-2.0 contains 60 CMR volumes of patients with CHD, each with a GT of eight structures \cite{pace_hvsmr-20_2024}. The original, uncropped volumes are used with the split of \cite{pace_learned_2022}: 48 training patients, which form $\RealDataset$, and 12 test patients, 2 mild or moderate and 10 severe. Only the training patients are used to generate synthetic pairs.

The 151 pairs of training patients with $J \geq 0.3$ give 302 ordered source-target pairs, interpolated with $\InterpWeight = 0.5$. After the discarding rules of Sect. \ref{sec:method}, 158 hearts remain, and each of them must pass four checks. First, its shape descriptors must lie within the range of the 48 real hearts, as in \cite{romero_clinically-driven_2021}: the volume and the median medial radius of each chamber, and the median radius along the centerline of each vessel. Both radii are measured as the distance from the boundary on the medial axis given by the average outward flux (AOF) \cite{siddiqi_hamilton-jacobi_2002}, which is a surface for the chambers and a curve, obtained by thinning, for the vessels. Second, each contact of the source must keep at least 30\% of its area. Third, the deformation must stay moderate: the 95th percentile of the vertex displacement must not exceed 30~mm, and the volume of each chamber must stay between half and twice that of the source. Fourth, hearts with visible artifacts are removed by visual inspection. At most four hearts per source patient are kept, preferring the least deformed, for a total of 48 synthetic pairs.

Segmentation uses the 3D full-resolution configuration of nnU-Net \cite{isensee_nnu-net_2021} with its default settings, trained once for 1000 epochs on all the cases of each of five training sets: the 48 real patients (48R), 48R with 26 or 48 synthetic pairs (48R+26S and 48R+48S), 26 real patients with the 48 synthetic pairs (26R+48S), and the synthetic pairs alone (48S). The 26 real patients and the 26 synthetic pairs are drawn at random with a fixed seed, keeping the proportion of severe cases of the full set, where a synthetic pair takes the category of its source patient. Accuracy is measured by the Dice score on test patients, averaged over mild and moderate cases, severe cases and all cases, and over the four chambers (LV, RV, LA, RA) and the four great vessels (AO, PA, SVC, IVC).

The ablation of Sect. \ref{sec:ablation} adds two terms, with unit weight, to the Dice and cross-entropy loss of nnU-Net, and computes them with the deep supervision weights of nnU-Net. The first term follows the Skeleton Recall loss \cite{leonardis_skeleton_2024}: it is one minus the mean probability that the network assigns to each structure on its skeleton, dilated by two voxels within the structure, with the skeleton replaced by the AOF medial axis used for the shape descriptors. The second term is the mean of $\rho/(1+\rho)$ over the voxels of each structure, weighted by the predicted probability, where $\rho$ is the distance from the GT divided by the medial radius at the nearest point of the axis, so it is zero when the prediction lies inside the GT. The distance transform of the GT is also used in pediatric cardiac MRI \cite{decourt_semi-supervised_2020}, but to give more weight to the pixels near the GT boundary.

\hTwoSpacePre
\subsection{Anatomical Plausibility of Generated Hearts}
\hTwoSpacePost
Unlike conventional spatial augmentation, our framework generates new congenital heart anatomies by combining morphological variations from patients with similar clinical labels. Out of the 158 hearts generated following contact-guided recomposition, 110 (69.6\%) passed the shape descriptor check and 86 (54.4\%) the contact check. A total of 65 hearts passed both, of which 58 passed the deformation check and 53 passed visual inspection, and 48 of them were kept for downstream evaluation.

\begin{figure}[t]
    \centering
    \includegraphics[width=0.70\textwidth]{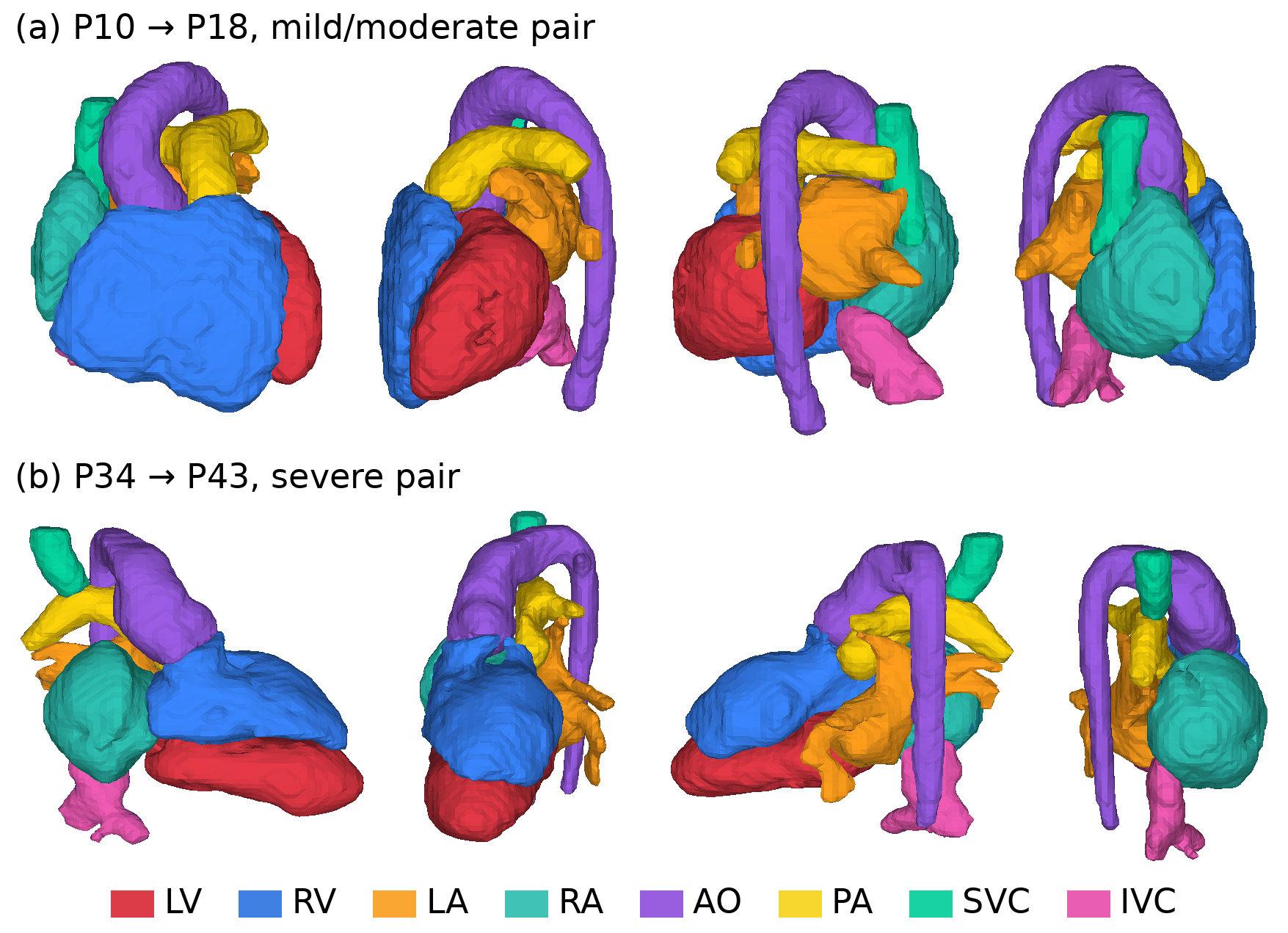}
    \vspace{-3mm}
    \caption{Multi-view visualization of two synthetic congenital hearts generated through midpoint interpolation ($\alpha=0.5$), followed by contact-guided recomposition: (a) source patient 10 and target patient 18, mild/moderate pair, (b) source patient 34 and target patient 43, severe pair. Each heart is shown from four viewpoints rotated by $90^\circ$, which reveal the spatial organization of the four cardiac chambers and four great vessels.}
    \label{fig:synthetic_hearts}
    \vspace{-2mm}
\end{figure}

\begin{figure}[!t]
    \centering
    \includegraphics[width=0.75\textwidth]{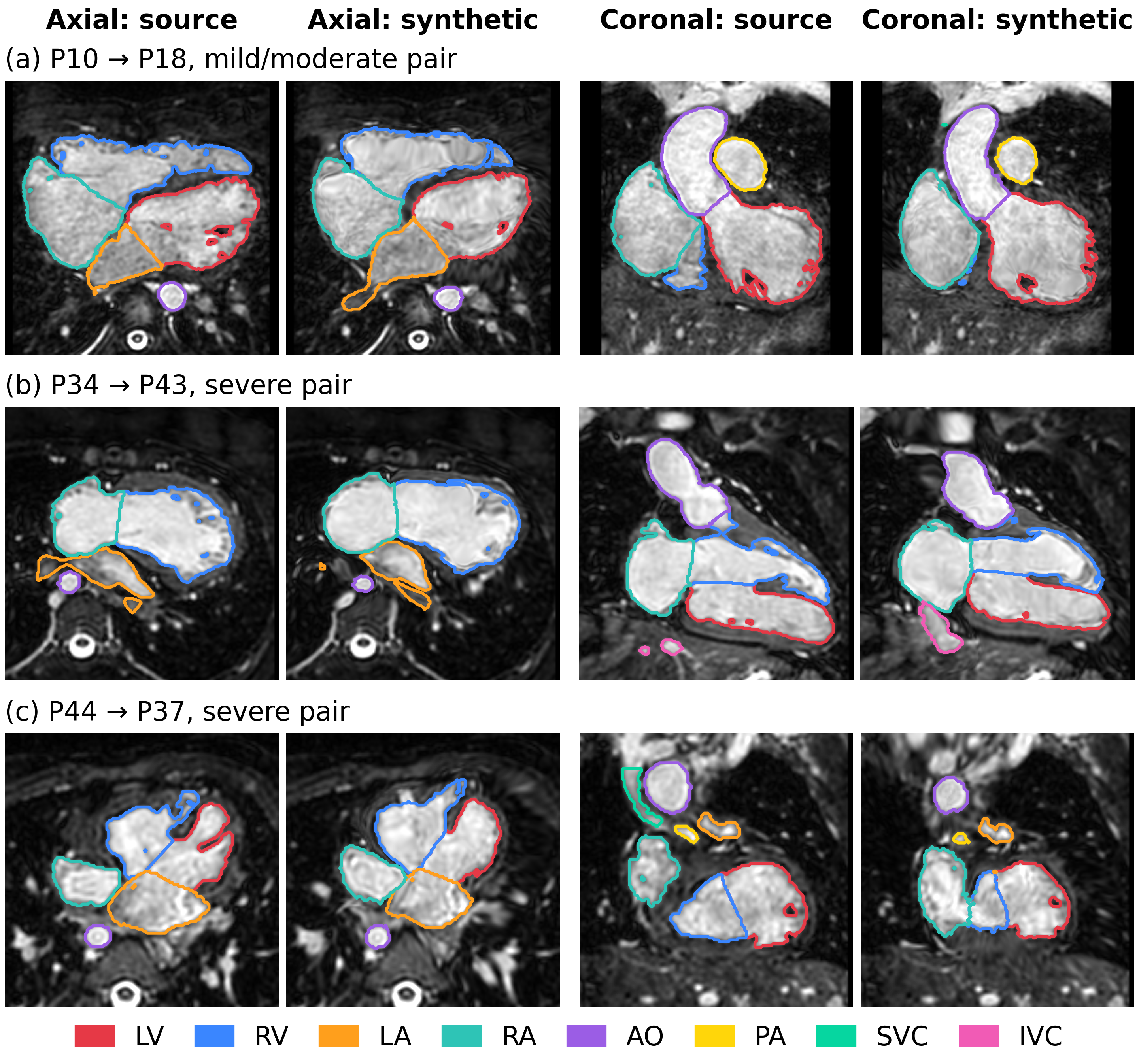}
    \vspace{-3mm}
    \caption{Synthetic CMR volumes and GTs for one mild/moderate pair and two severe pairs (source $\rightarrow$ target). For each pair, axial and coronal slices of the source and synthetic CMR volumes are shown at the same position and with the same gray-level window, with the contours of the real and synthetic GT, respectively.}
    \label{fig:qualitative_synthesis}
    \vspace{-3mm}
\end{figure}

Figure \ref{fig:synthetic_hearts} presents multiple views of two synthetic hearts generated through midpoint interpolation from a mild/moderate pair (patients 10 and 18) and a severe pair (patients 34 and 43). Although the eight cardiac structures are interpolated independently, their recomposition produces a spatially coherent whole-heart anatomy, illustrating how structure-specific morphological variations can be integrated into a unified 3D representation.
Axial and coronal views in Fig. \ref{fig:qualitative_synthesis} illustrate the morphological variations introduced across CHD severities and the spatial correspondence between the synthetic CMR volumes and their GTs. Selected examples demonstrate the ability of the framework to accommodate variations in chamber morphology, vascular geometry, and spatial arrangement, including complex severe CHD configurations, while retaining recognizable cardiac anatomy and CMR image characteristics.

\hTwoSpacePre
\subsection{Blinded Clinical Assessment of Image Realism}
\hTwoSpacePost
Beyond geometric plausibility, an important measure of synthesis quality is how closely the synthetic pairs resemble real clinical data. A cardiovascular radiologist with nine years of clinical experience in cardiac imaging performed a blinded evaluation of 50 cases, comprising 25 real and 25 synthetic CMR volumes. The radiologist was informed that the cohort contained both real and synthetic cases but was blinded to their individual identities. Each case was presented through three orthogonal CMR views with corresponding anatomical contours, and the radiologist was asked to distinguish real from synthetic cases. One synthetic case was not rated, because the radiologist judged it identical to another synthetic case generated from the same source.

\begin{figure}[!t]
    \centering
    \includegraphics[width=0.75\textwidth]{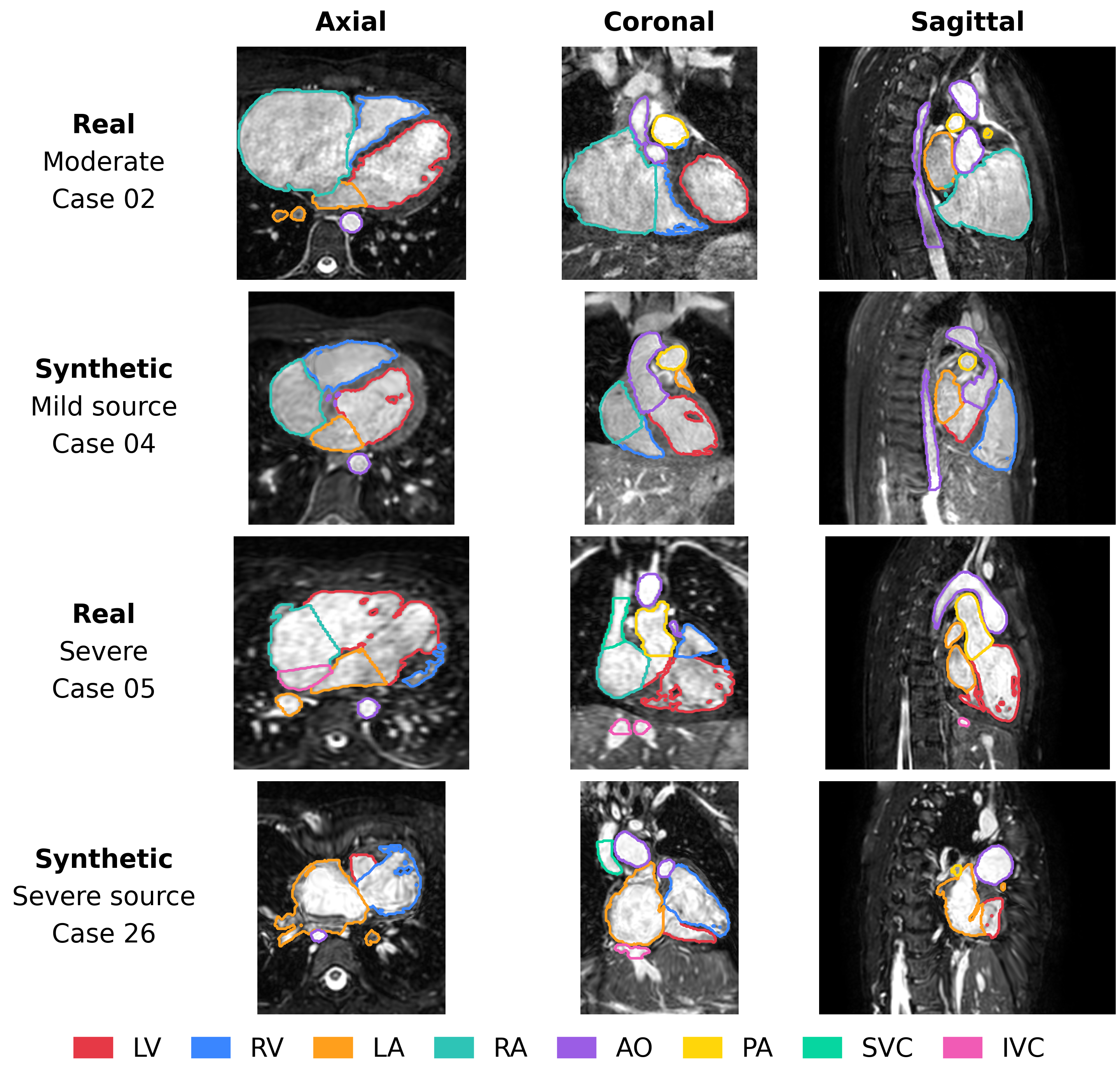}
    \vspace{-4mm}
    \caption{Selected real and synthetic pairs from the blinded clinical evaluation. Axial, coronal, and sagittal
    CMR slices with anatomical contours illustrate the visual
    similarities between real and synthesized cardiac anatomies
    across different CHD severities.}
    \label{fig:clinical_evaluation}
    \vspace{-4mm}
\end{figure}

As shown in Table \ref{tab:clinical_evaluation}, the radiologist correctly identified the origin of only 29 of the 49 valid cases (59.2\%). Interestingly, 11 of 25 real cases (44.0\%) were perceived as synthetic, while 9 of 24 synthetic cases (37.5\%) were perceived as real, providing clinical evidence of their visual plausibility. Selected examples in Fig. \ref{fig:clinical_evaluation} further illustrate these visual similarities across different CHD severities, including complex chamber and vascular configurations. Qualitative feedback identified increased image smoothness and reduced noise as distinguishing characteristics of synthetic CMR volumes, consistent with the interpolation inherent in the image deformation process.

\begin{table}[t]
    \centering
    \caption{Confusion matrix of the blinded clinical evaluation
    across 49 valid responses. Percentages are normalized by
    actual class. Overall discrimination accuracy was 59.2\%.}
    \vspace{-3mm}
    \label{tab:clinical_evaluation}
    \begin{tabular}{lcc}
        \hline
        & \multicolumn{2}{c}{Clinician classification} \\
        \cline{2-3}
        Actual class & Real & Synthetic \\
        \hline
        Real ($n=25$)      & 14 (56.0\%) & 11 (44.0\%) \\
        Synthetic ($n=24$) & 9 (37.5\%) & 15 (62.5\%) \\
        \hline
    \end{tabular}
\end{table}

\hTwoSpacePre
\subsection{Downstream Segmentation Utility}
\hTwoSpacePost
Having assessed anatomical plausibility and visual realism, we investigate whether the synthetic pairs capture meaningful anatomical variation for downstream segmentation. Table \ref{tab:segmentation_results} summarizes performance across different proportions of real and synthetic training data, separately evaluating disease severity and anatomical structure groups. Augmenting the complete real training set with 26 or 48 synthetic pairs maintained comparable overall segmentation accuracy (84.4\% versus 84.5\%), while improving mild-to-moderate case Dice from 90.5\% to 91.1\% and 91.4\%, respectively. Vascular segmentation benefited more substantially, increasing from 83.4\% to 85.2\% and 85.1\%, respectively, despite a corresponding reduction in chamber segmentation accuracy. Reducing the real training set to 26 cases and supplementing it with 48 synthetic pairs lowered overall Dice from 84.5\% to 83.4\% while retaining improved vascular segmentation relative to the real-only baseline. Notably, training exclusively on 48 synthetic pairs achieved an overall Dice of 79.0\%, retaining 93.5\% of real-only segmentation performance without direct exposure to unmodified real volumes during segmentation training. Synthetic-only training achieved 88.3\% and 77.0\% Dice on mild-to-moderate and severe cases, respectively, demonstrating that the synthetic pairs capture substantial task-relevant anatomical and imaging information.

\begin{table}[t]
    \centering
    \caption{Whole-heart segmentation performance across different
    proportions of real (R) and synthetic (S) training pairs using standard nnU-Net supervision. Results are reported as
    mean Dice (\%). Best results are highlighted in bold.}
    \vspace{-2mm}
    \label{tab:segmentation_results}
    \setlength{\tabcolsep}{4pt}
    \small
    \begin{tabular}{lcrrrrr}
        \hline
        Training data & Synth. & Mild/Mod. & Severe & All & Vessels & Chambers \\
        \hline
        48R       & 0\%   & 90.5 & \textbf{83.2} & \textbf{84.5} & 83.4 & \textbf{85.7} \\
        48R + 26S & 35\%  & 91.1 & 83.0 & 84.4 & \textbf{85.2} & 83.5 \\
        48R + 48S & 50\%  & \textbf{91.4} & 82.9 & 84.4 & 85.1 & 83.6 \\
        26R + 48S & 65\%  & 91.1 & 81.7 & 83.4 & 83.9 & 82.9 \\
        48S       & 100\% & 88.3 & 77.0 & 79.0 & 79.6 & 78.3 \\
        \hline
    \end{tabular}
\end{table}

Structure-level analysis revealed consistent pulmonary artery segmentation improvements across mixed training configurations, particularly in patient 56, where Dice increased from approximately 55\% to 92\%. Conversely, right atrial Dice declined by 7--9 points across mixed configurations and by 17 points with synthetic-only training, with errors consistently affecting three severe cases. These structure-dependent effects, obscured by aggregate metrics, highlight the potential of synthetic augmentation to enrich vascular morphological representations and point to opportunities to improve chamber synthesis.
\hTwoSpacePre
\subsection{Ablation Study: Effect of Skeleton-Guided Supervision} \label{sec:ablation}
\hTwoSpacePost
Given the importance of anatomical continuity in congenital heart segmentation, we investigated whether explicit skeleton-guided supervision could further improve performance.
As shown in Table~\ref{tab:skeleton_results}, additional supervision did not improve segmentation, although the mean probability on the axis reached about 0.97 on the training patches in the last epoch. With real-only training, severe-case Dice decreased from 83.2\% to 81.2\%, while adding 48 synthetic pairs partially restored performance to 81.6\% under AOF supervision. Qualitative inspection revealed chamber identity errors in patient 31, with the left ventricle misclassified as the right ventricle and the right atrium as the left atrium. These findings suggest that geometric continuity alone cannot guarantee correct anatomical labeling in complex congenital configurations.
\begin{table}[t]
    \centering
    \caption{Ablation of AOF-based skeleton supervision across
    real and synthetic training configurations. Results are
    reported as mean Dice (\%).}
    \vspace{-2mm}
    \label{tab:skeleton_results}
    \setlength{\tabcolsep}{5pt}
    \small
    \begin{tabular}{lrrrr}
        \hline
        & \multicolumn{2}{c}{Standard Loss}
        & \multicolumn{2}{c}{+ AOF Loss} \\
        \cline{2-3}\cline{4-5}
        Training data & Mild/Mod. & Severe & Mild/Mod. & Severe \\
        \hline
        48R       & 90.5 & 83.2 & 90.4 & 81.2 \\
        48R + 48S & 91.4 & 82.9 & 91.4 & 81.6 \\
        48S       & 88.3 & 77.0 & 87.7 & 77.3 \\
        \hline
    \end{tabular}
    \vspace{-3mm}
\end{table}

\hOneSpacePre
\section{Discussion} \label{sec:discussion}
\hOneSpacePost
Generating realistic congenital heart anatomies from limited annotated data requires more than synthesizing plausible individual structures. The spatial relationships between cardiac structures are often defining characteristics of congenital abnormalities. By combining structure-specific anatomical correspondence, functional map-based shape interpolation, contact-guided recomposition, and anatomically driven image deformation, the proposed framework addresses these requirements without training a generative network.
Our findings provide complementary geometric, clinical, and downstream evidence supporting the plausibility and utility of the synthetic pairs. Quantitative anatomical assessments demonstrate that synthetic morphological characteristics are consistent with real anatomies, while blinded clinical evaluation reveals high perceived authenticity. Most importantly, synthetic-only training retains 93.5\% of real-only segmentation performance (Table~\ref{tab:segmentation_results}), demonstrating that anatomically guided synthesis captures meaningful features. Augmenting real data with synthetic pairs further improves vascular segmentation while maintaining comparable accuracy.

Structure-wise results reveal a distinction
between vascular and chamber morphology in synthetic samples.
Vessels are characterized by their centerline geometry
and local caliber, whereas compact chambers exhibit more complex
surface variability and spatial relationships. The 
improvements in pulmonary artery segmentation suggest that
structure-wise interpolation can enrich the representation of
vascular morphologies. Conversely, persistent right atrial errors indicate that certain chamber configurations remain inadequately represented.
As generation relies on midpoint interpolation between patients
with similar clinical labels, the synthesized hearts primarily explore local
variations within the training distribution. Consequently, the
framework may be more effective at enriching existing morphological
patterns than introducing unseen congenital
configurations.
The ablation study further distinguishes geometric preservation
from semantic anatomical correctness. Despite a high probability on the axis during training, AOF-based supervision did not improve segmentation and was associated with chamber identity errors in one severe patient, suggesting that local geometric constraints alone may not resolve the complex anatomical relationships encountered in severe CHD.

Several limitations remain. Anatomical quality control may favor configurations that are easier to interpolate, potentially restricting synthetic heart diversity. Deforming existing CMR volumes introduces smoothing and reduces image noise, limiting the diversity of image appearance. The small test cohort, particularly the two mild-to-moderate cases, single-reader clinical assessment, and single training run per configuration also limit conclusions regarding generalizability and statistical significance. Future work will explore more diverse interpolation strategies, diagnosis-specific priors, improved chamber-specific correspondences, and texture-preserving CMR synthesis.

\hOneSpacePre
\section{Conclusion}
\label{sec:conclusion}
\hOneSpacePost

We introduced an anatomically grounded framework for synthesizing
congenital heart anatomies and their corresponding CMR volumes
through structure-wise shape interpolation, contact-guided
recomposition, and anatomically driven image deformation.
The synthetic data capture sufficient anatomical and imaging
information to support whole-heart segmentation even when used
as the sole source of training data, while their integration
with real data enhances vascular segmentation and maintains
comparable accuracy. By exploiting inter-patient anatomical
variation rather than training a generative model, the proposed framework offers a controllable strategy
for expanding scarce annotated datasets, opening new opportunities
for anatomically informed data synthesis in rare and morphologically
heterogeneous diseases. The explicit shape information used here, such as surface meshes and medial axes, could also simplify an extension to 4D (3D + time) CMR. Between frames of one patient the motion is small, so correspondences could be found by a rigid and then a non-rigid alignment, and interpolating them would give intermediate frames constrained to the patient anatomy, rather than blending image intensities.

%
%
%
\bibliographystyle{splncs04}
\bibliography{references}

\end{document}